\documentclass[letterpaper]{article} 
\usepackage[preprint]{aaai2027}  
\usepackage[hyphens]{url}  
\usepackage{graphicx} 
\usepackage{natbib}  
\usepackage{caption} 
\usepackage{algorithm}
\usepackage{algorithmic}

\usepackage{newfloat}
\newcommand{\cslfind}{\textbf{\texttt{CSL}-\texttt{FIND}}}
\newcommand{\findslt}{\textbf{\texttt{FIND}-\texttt{SLT}}}

\usepackage{pifont}
\usepackage{multirow}
\usepackage{amsmath}
\usepackage[table]{xcolor}
\usepackage{amssymb}
\usepackage{booktabs}
\usepackage{listings}
\DeclareCaptionStyle{ruled}{labelfont=normalfont,labelsep=colon,strut=off} 
\floatstyle{ruled}
\newfloat{listing}{tb}{lst}{}
\floatname{listing}{Listing}

\usepackage{booktabs}

\title{FIND: Boosting Gloss-Free Sign Language Translation with Fine-Grained Action
Descriptions}
\author{
    Written by AAAI Press Staff\textsuperscript{\rm 1}\thanks{With help from the AAAI Publications Committee.}\\
    AAAI Style Contributions by Peter Patel Schneider,
    Sunil Issar,\\
    J. Scott Penberthy,
    George Ferguson,
    Hans Guesgen,
    Francisco Cruz\equalcontrib\corresponding,
    Marc Pujol-Gonzalez\equalcontrib\corresponding
}
\affiliations{
    \textsuperscript{\rm 1}Association for the Advancement of Artificial Intelligence\\

    1101 Pennsylvania Ave, NW Suite 300\\
    Washington, DC 20004 USA\\
    proceedings-questions@aaai.org
}

\title{FIND: Boosting Gloss-Free Sign Language Translation with Fine-Grained Action
Descriptions}
\author {
    Rui Zhao\textsuperscript{\rm 1,\rm 3,\rm 4}\equalcontrib,
    Xuewen Zhong\textsuperscript{\rm 1,\rm 3,\rm 4}\equalcontrib,
    Yuegan Yi\textsuperscript{\rm 1,\rm 3,\rm 4},
    Haoran Chen\textsuperscript{\rm 1,\rm 3,\rm 4},\\
    Xiaoyun Zheng\textsuperscript{\rm 1,\rm 3,\rm 4},
    Jiaqi Song\textsuperscript{\rm 2,\rm 3,\rm 4}
    and Yidong Chen\textsuperscript{\rm 1,\rm 3,\rm 4}\corresponding
}

\affiliations {
    \textsuperscript{\rm 1}School of Informatics, Xiamen University, China\\
    \textsuperscript{\rm 2}Institute of Artificial Intelligence, Xiamen University, China\\
    \textsuperscript{\rm 3}Key Lab of Digital Protection and Intelligent Processing of Intangible
Cultural Heritage of Fujian-Taiwan (XMU), Ministry of Culture and Tourism, China\\
    \textsuperscript{\rm 4}National Language Resources Monitoring and
Research Center for Education and Teaching Media, Xiamen University, China\\   
    \{zhsqzr, xwzhong\}@stu.xmu.edu.cn, ydchen@xmu.edu.cn
}

\begin{document}

\maketitle

\begin{abstract}
Accurate sign language translation (SLT) relies on a precise understanding of sign actions. 
While gloss-based supervision has demonstrated empirical gains in SLT performance, its costly expert annotation and dependence on language-specific lexicons and conventions have motivated a shift toward gloss-free SLT. 
Such gloss-free methods, however, rely exclusively on target sentences, which capture overall semantics but provide limited supervision for the underlying sign actions. 
Recent efforts leverage multi-modal large language models to generate textual descriptions as auxiliary supervision, yet these descriptions remain coarse-grained and often omit or inaccurately characterize critical articulatory attributes, such as hand-shape, palm orientation, movement trajectory, signing location, and non-manual cues. 
To address these limitations, we introduce \cslfind{}, the first manually curated Chinese Sign Language dataset featuring fine-grained natural-language action descriptions. 
Constructed from the multi-instance sign videos of CSL-Daily and grounded in the \textit{National Common Sign Language Dictionary}, it provides reliable action-semantic annotations through cross-video verification and dictionary-guided normalization. 
Building on these annotations, we propose \findslt{}, a gloss-free SLT framework that jointly models sign videos, action descriptions, and target sentences. It aligns the three modalities through contrastive vision-language pre-training and transfers action-semantic knowledge from descriptions to videos during SLT fine-tuning via joint translation objectives and token-level Kullback-Leibler (KL) divergence regularization. The learned video-to-description alignment further enables transfer to datasets without action descriptions by providing latent action-semantic priors. 
Experiments show the effectiveness of the introduced fine-grained descriptions, achieving BLEU-4 scores of 23.51 on CSL-Daily. 
Without target-domain action descriptions, it further achieves BLEU-4 scores of 27.62 and 19.77 on PHOENIX14T and OpenASL, respectively, demonstrating strong effectiveness and cross-lingual transferability.

\end{abstract}


\begin{figure}[t]
\centering
\includegraphics[width=\linewidth]{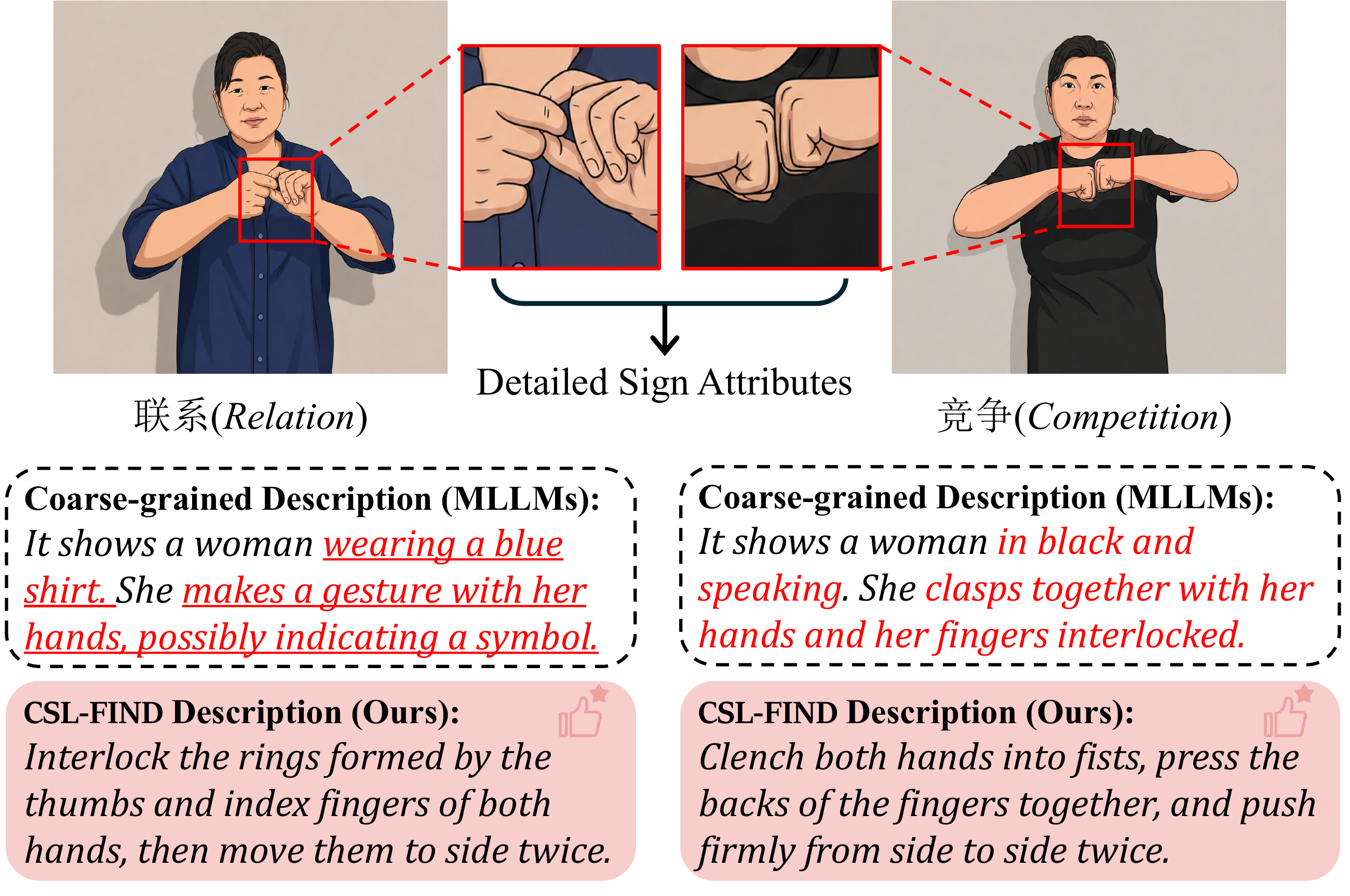}
\caption{
Comparison between MLLM-generated descriptions and the fine-grained action annotations in \cslfind{} for two visually similar signs. 
MLLMs~\cite{kim2025mmslt} may focus on irrelevant visual content or inaccurately describe the underlying sign actions (shown in underlined red text). 
In contrast, \cslfind{} explicitly characterizes linguistically meaningful articulatory attributes, such as hand-shape, finger configuration, palm orientation, movement, and hand interaction, that distinguish individual signs in detail. 
}
\label{fig_introduction}
\end{figure}

\section{Introduction}

Sign language is a primary means of communication for Deaf and hard-of-hearing communities, conveying linguistic meaning through sequences of coordinated manual and non-manual signs. 
Each sign is characterized by a combination of linguistically meaningful action attributes, including hand-shape, finger configuration, palm orientation, movement direction, motion trajectory, signing location, body posture, facial expression, and other non-manual cues. 
These attributes jointly determine how a sign is articulated and interpreted, while even subtle variations in a single attribute may alter its linguistic meaning. 
Accurate understanding of these fine-grained action attributes is essential for sign language translation (SLT), which translates continuous sign language videos into spoken-language sentences. 
Therefore, the subtle variations, complex coordination, and temporal dynamics make SLT particularly challenging~\cite{atwellStudyingMitigatingBiases2024, huffmanWeUseIt2025}.


To facilitate sign representation learning, traditional SLT systems typically employ gloss annotations\footnote{Glosses are word-level annotations aligned with sign language videos, capturing the lexical and semantic units of signed entries.} as intermediate supervision, providing discrete symbolic representations of the signs appearing sequentially in a video~\cite{camgoz2018nslt, camgoz2020slrt, chen2022mmtlb, chen2022ts-slt, zhao2024cv-slt, fuSignerDiversitydrivenData2024a,zhangDynamicFeatureFusion2025, wong2024sign2gpt, zhaoVariationalSignLanguage2026, zhaoVariationalNearestNeighbor2026}. 
Nevertheless, glosses require costly expert annotation, while their reliance on language-specific lexicons and conventions limits scalability and transferability across sign languages.
These limitations have driven growing interest in gloss-free SLT through constructing pseudo-glosses~\cite{wong2024sign2gpt, guo2025bridging}, leveraging the generation capabilities of large language models (LLMs)~\cite{wong2024sign2gpt,  hwangEfficientGlossFreeSign2025}, adopting Cross-lingual contrastive learning~\cite{zhou2023gloss, chen2025c2rl, laiSelectiveContrastiveLearning2026a}, utilizing pose information~\cite{liUniSignUnifiedSign2025,gueuwouSHuBERTSelfSupervisedSign2025,lin2023gloss,fishGeoSignHyperbolicContrastive2025}
and incorporating additional large-scale sign language data~\cite{liangLLaVASLTVisualLanguage2024a, liUniSignUnifiedSign2025, gueuwouSHuBERTSelfSupervisedSign2025, fishGeoSignHyperbolicContrastive2025}. 
Most of these methods are still trained primarily with target translations as sentence-level weak supervision, which conveys overall semantics but provides limited information about the underlying sign actions. 
More recently, several studies~\cite{asasi2025beyond,kim2025mmslt} have employed multi-modal large language models (MLLMs) to generate textual descriptions of sign videos for action-level supervision.
Since general-purpose MLLMs are not specifically optimized for sign language understanding, their descriptions often capture only coarse action patterns and may omit or misrepresent critical details~\cite{inanSignAlignLMIntegratingMultimodal2025}. 
Such descriptions fail to explicitly characterize the hand-shape, palm orientation, movement, location, and other fine-grained attributes that distinguish individual signs, as illustrated in Figure~\ref{fig_introduction}.

In this work, we address the limited action-level supervision in existing gloss-free SLT methods by introducing \cslfind{}, a Chinese Sign Language (CSL) dataset featuring fine-grained action descriptions.
To our knowledge, \cslfind{} is the first manually curated CSL dataset with action-level natural-language annotations. It is constructed from the publicly available CSL-Daily dataset~\cite{zhou2021signbt} and grounded in the authoritative \textit{National Common Sign Language Dictionary}~(CNSL)~\cite{jinLargeDatasetCovering2025}~(\S\ref{sec_annotation_principle}).
Each annotation describes the visual realization of a sign sequence through fine-grained articulatory attributes, including hand-shape, palm orientation, movement, signing location, and non-manual cues, thereby providing richer action-semantic supervision than sentence-level target translations.
We also retain instances involving air-writing, finger-spelling, and the manual alphabet to support further research on distinctive manual articulations. 
To ensure annotation reliability, we exploit the multi-instance structure of CSL-Daily, in which each target sentence is paired with a gloss sequence and multiple independently recorded sign videos, enabling cross-video comparison and consistency verification (\S\ref{sec_annotation_procedure}). 
Guided by the terminology, granularity, and descriptive conventions of CNSL, we construct gloss-level action descriptions, organize them according to the annotated gloss sequence, and refine their linguistic coherence using an LLM while preserving the underlying action content.

Building on these annotations, we develop \findslt{}, a gloss-free SLT framework that exploits fine-grained action descriptions as action-semantic supervision during both vision-language pre-training (VLP) and SLT fine-tuning.
During VLP, sign videos, action descriptions, and target sentences are independently encoded and contrastively aligned in a shared semantic space.
During SLT fine-tuning, \findslt{} jointly optimizes description-to-text and sign-to-text translation objectives, while employing Kullback-Leibler (KL) divergence regularization to transfer action-semantic knowledge from descriptions to sign videos through token-level distribution alignment.
Experimental results on CSL-Daily demonstrate the effectiveness of incorporating fine-grained action-semantic knowledge, improving the baseline by 2.81 BLEU-4 points to 23.51.
Furthermore, we investigate whether the action-semantic knowledge learned from \cslfind{} can generalize across different sign languages.
For datasets without explicit action descriptions, we leverage the video-description alignment pre-trained on \cslfind{} to project target-domain sign videos into the description-semantic space (\S\ref{sec_cl_transfer}).
The resulting representations serve as latent action-semantic priors for SLT.
Without requiring any target-domain action descriptions, it achieves BLEU-4 scores of 27.62 and 19.77 on PHOENIX14T~\cite{camgoz2020slrt} and OpenASL~\cite{shi2022openasl}, respectively, demonstrating the cross-lingual transferability of the learned action-semantic knowledge (\S\ref{sec_exp_transfer}).

\section{Annotation of \cslfind{} }\label{sec_cslfind}
This section introduces the construction of \cslfind{}, including the principles for selecting the source dataset and the procedure for generating fine-grained action descriptions.

\begin{figure*}[t]
\centering
\includegraphics[width=\linewidth]{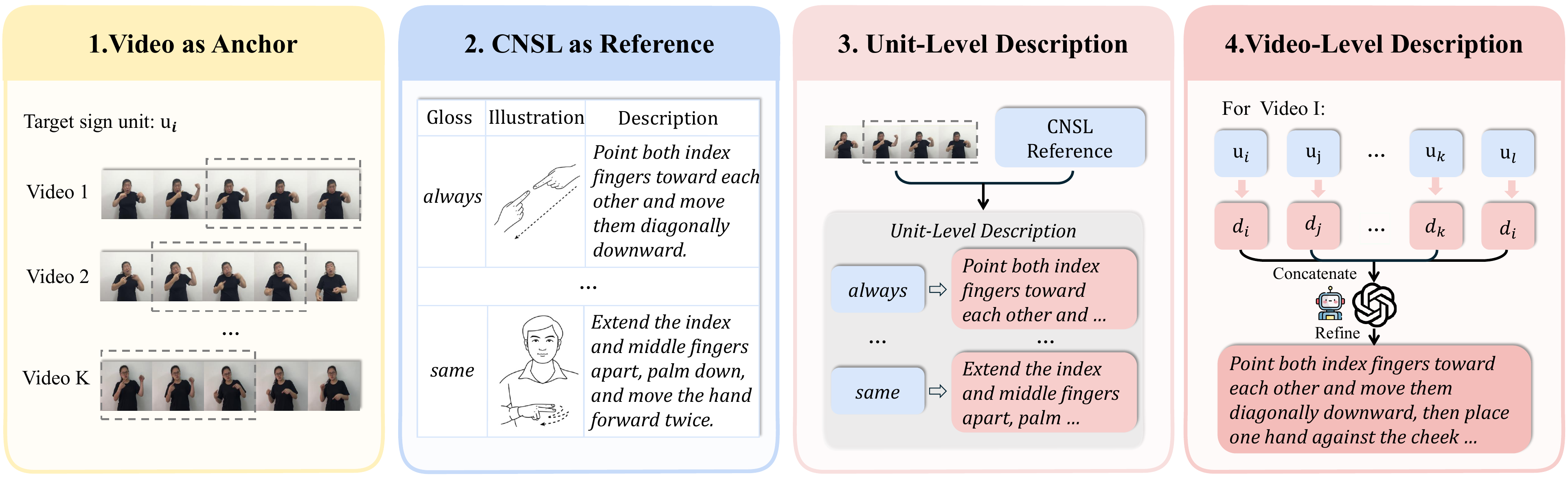}
\caption{
Overview of the \cslfind{} annotation pipeline. 
Multiple video instances provide cross-video evidence for stable articulatory attributes, while CNSL supplies standardized terminology, granularity, and descriptive conventions. 
These complementary references are used to construct fine-grained gloss-level descriptions, which are then organized according to the gloss sequence and linguistically refined by an LLM to obtain a coherent video-level description.
}
\label{fig_annotation}
\end{figure*}

\subsection{Annotation Principle}\label{sec_annotation_principle}

The candidate dataset selected for subsequent fine-grained description annotation was curated based on four rigorous criteria: 
public accessibility, reliable source annotations, multi-instance recordings, and compatibility with an authoritative sign language reference.

First, using a publicly available dataset facilitates reproducibility, comparison with existing SLT methods, and reuse by subsequent studies. 
Second, the source data should provide reliable alignments among sign videos, gloss sequences, and target sentences, since annotation errors in the original dataset may propagate into the resulting action descriptions. 
Third, a multi-instance structure is desirable because independently recorded videos of the same linguistic content enable cross-video comparison. Such comparison helps distinguish stable articulatory attributes from signer-specific variations, occlusion, or ambiguous motion. 
Finally, an authoritative reference is required to maintain consistent terminology, annotation granularity, and descriptive conventions.

Based on these criteria, we select CSL-Daily~\cite{zhou2021signbt} as the source dataset. It is a publicly available continuous CSL dataset that provides aligned sign videos, gloss sequences, and spoken-language sentences. Each target sentence is associated with a gloss sequence and multiple independently recorded sign videos, supporting cross-instance verification of the corresponding sign actions. In addition, the dataset was constructed through systematic data collection, providing a reliable basis for further annotation. 
We adopt the \textit{National Common Sign Language Dictionary}~\cite{jinLargeDatasetCovering2025} as the primary annotation reference. CNSL provides standardized action descriptions for CSL sign entries at the word level, guiding our terminology, granularity, and descriptive structure. The annotations focus on visually observable and linguistically meaningful attributes, including hand-shape, finger configuration, palm orientation, movement direction, motion trajectory, signing location, body posture, facial expression, and other non-manual cues. We also preserve distinctive articulatory forms, such as air-writing, finger-spelling, and the manual alphabet, for further study.

\subsection{Annotation Procedure}\label{sec_annotation_procedure}

Four general annotators and one sign-language expert collaborated on annotation. The annotators drafted natural-language action descriptions, and the expert reviewed and corrected the descriptions without involvement in drafting. 

The annotation process comprises initial sign-unit organization, cross-video verification, CNSL-guided normalization, sequence-level composition, and linguistic refinement (Figure~\ref{fig_annotation}). 
Though part of CSL-Daily, the gloss sequence serves only as an indexing anchor.
For each indexed sign unit, annotators examine its visual realizations across videos and construct an initial natural-language description based on the observed articulatory process.
The description characterizes the visible articulatory process, covering attributes such as hand-shape, palm orientation, movement, signing location, and relevant non-manual cues.
The description is then verified through cross-video comparison. Stable action attributes consistently observed across multiple instances are retained, while incidental signer-specific variations are not overemphasized. 
These videos also provide complementary visual evidence when attributes are ambiguous in a single video. 
%
Following cross-video verification, CNSL is used to normalize the terminology, granularity, and descriptive conventions of the annotations. 
For the 1,005 glosses covered by CNSL, representing 50.25\% of the CSL-Daily gloss vocabulary,
we directly adopt their official action descriptions. For uncovered glosses, descriptions are constructed by referring to semantically related entries and established descriptive patterns in the dictionary. This dictionary-guided normalization ensures consistent descriptions across different glosses while preserving the action details verified from the videos.

The resulting gloss-level descriptions are ordered and concatenated according to the gloss sequence in CSL-Daily, producing an initial sequence-level description that preserves the temporal order of the sign actions. 
Since direct concatenation may result in fragmentation and repetition, an LLM, i.e., GPT-5, is finally employed to improve linguistic fluency and syntactic coherence.
The LLM performs linguistic refinement exclusively. It reorganizes clauses, removes redundancy, preserves action order, and does not introduce new action content, yielding a unified, fine-grained description for each sign video, 
Details of CNSL, statistics, quality validation, and the LLM refinement are given in Appendix~B.

\begin{figure*}[t]
\centering
\includegraphics[width=\linewidth]{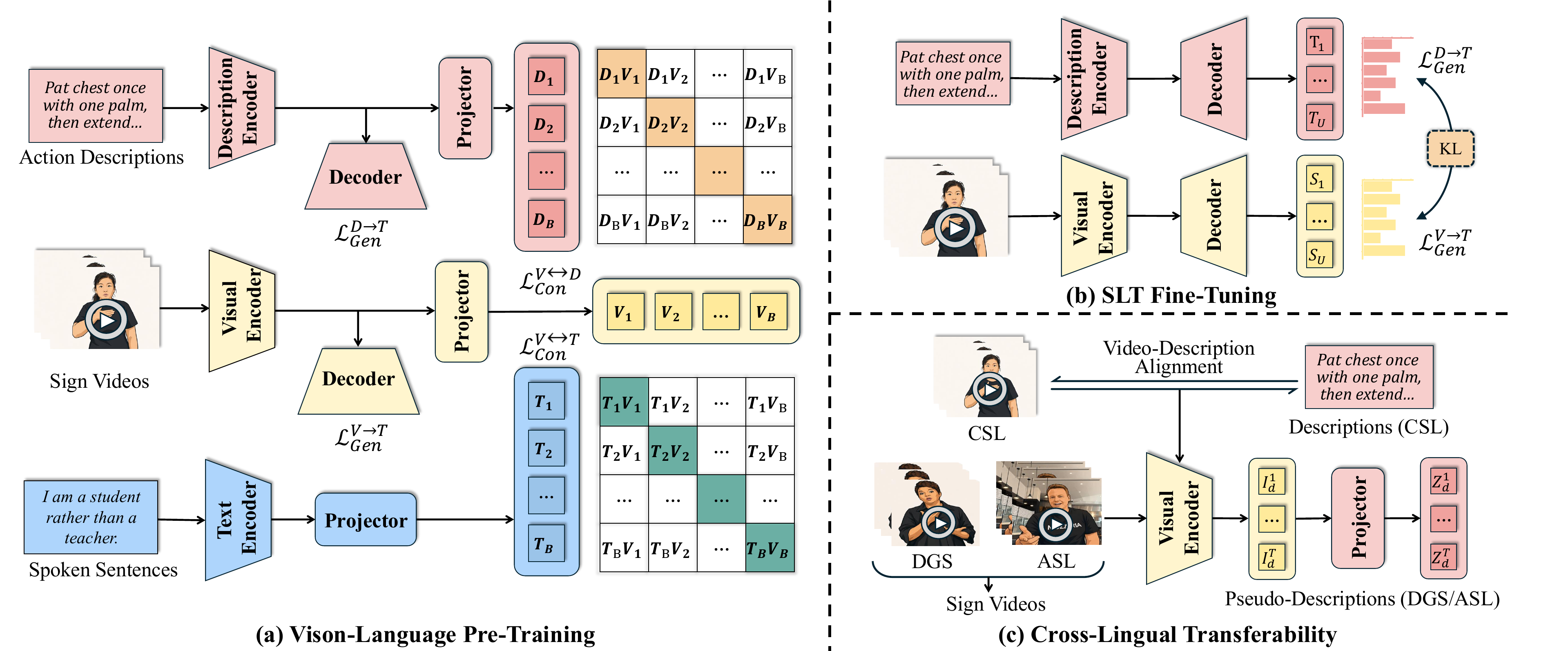}
\caption{
Overview of \findslt{}. 
(a) Vision-Language Pre-Training jointly performs cross-modal alignment and conditional generation. 
(b) SLT Fine-Tuning transfers action-semantic knowledge from descriptions to videos via token-level KL divergence. 
(c) Cross-Lingual Transferability transfers the learned Video--Description alignment from \cslfind{} (CSL) as latent action-semantic priors to generate pseudo-descriptions for German (DGS) and American Sign Language (ASL).
}
\label{fig_model}
\end{figure*}

\section{Methods}
The proposed \findslt{} (Figure~\ref{fig_model}) learns action-aware representations from sign videos, descriptions, and target sentences. Pre-training jointly performs cross-modal alignment and conditional generation. Fine-tuning transfers description semantics via token-level KL divergence, while Video--Description alignment supports cross-lingual transfer.

\subsection{Vision-Language Pre-training} During vision-language pre-training, sign videos, fine-grained action descriptions, and target sentences are independently encoded and projected into a shared semantic space. We jointly optimize Video--Text and Video--Description contrastive objectives together with sign-to-text and description-to-text generation objectives.

\paragraph{Modality Encoders.}

Given an input sign language video $V=\{v_n\}_{n=1}^N$, the fine-grained natural-language action description $D=\{d_l\}_{l=1}^L$ and spoken target spoken sentence $T=\{t_u\}_{u=1}^U$, the modality encoders $\psi_{\mathrm{*}}(\cdot)$ transform them into a sequence of representations $I_{*}$:
\begin{equation}
I_V=\psi_{\mathrm{V}}(V),
\quad
I_D=\psi_{\mathrm{D}}(D),
\quad
I_T=\psi_{\mathrm{T}}(T),
\label{eq_1}
\end{equation}
where $I_V\in\mathbb{R}^{N\times d}$, $I_D\in\mathbb{R}^{L\times d}$, and $I_T\in\mathbb{R}^{U\times d}$ denote representations of sign video, action description, and target text, respectively.

The visual encoder $\psi_{\mathrm{V}}$ first employs a ResNet~\cite{heDeepResidualLearning2016} backbone to extract frame-level spatial features. The extracted features are subsequently processed by a TemporalConv module composed of stacked 1-D convolution, batch normalization, and ReLU layers to capture local temporal motion patterns. A mBART~\cite{liuMultilingualDenoisingPretraining2020} encoder adapted with LoRA~\cite{huLoRALowRankAdaptation2021} further models the temporal dependencies and produces the final video representation $I_V$.
The description encoder $\psi_{\mathrm{D}}$ is initialized from pre-trained mBART and adapted with LoRA to capture action-level semantic information. In contrast, the target-text encoder $\psi_{\mathrm{T}}$ remains frozen during training and serves as a stable sentence-level semantic anchor. 

After that, the three modality representations are mapped into a shared semantic space $Z_{*} = \phi_{\mathrm{*}} \left( I_* \right) $ through modality-specific projection heads $\phi_{\mathrm{*}}$. 

\paragraph{Cross-Modal Semantic Alignment.}
Video--Text alignment provides overall sentence-level semantics, whereas Video--Description alignment explicitly introduces fine-grained action-semantic supervision. 
We compute cross-modal matching scores by aggregating token-level similarities. Let $X$ and $Y$ denote two modalities, where $(X,Y)\in \{ (V,T),(V,D) \}$. For the $i$-th token of the $a$-th sample in modality $X$ and the $j$-th token of the $b$-th sample in modality $Y$, their corresponding shared semantic are $z_{a,i}^{X}$ and $z_{b,j}^{Y}$, and the cosine similarity is defined as: 
\begin{equation}
c_{a,b}^{X,Y}(i,j)
=
\frac{z_{a,i}^{X\top}z_{b,j}^{Y}}
{||z_{a,i}^{X}||_2 \cdot ||z_{b,j}^{Y}||_2}.
\label{eq_2}
\end{equation}

For each token in modality $X$, we apply a softmax over all tokens of the candidate sample in modality $Y$ to obtain aggregated similarities following~\citeauthor{chengCiCoDomainAwareSign2023}~\shortcite{chengCiCoDomainAwareSign2023}:
\begin{equation}
\begin{gathered}
S_{a,b}^{X\rightarrow Y}
= 
\frac{1}{N_X}
\sum_{i=1}^{N_X}
\sum_{j=1}^{N_Y}
\alpha_{a,b}^{X\rightarrow Y}(i,j)
c_{a,b}^{X,Y}(i,j), \\
\alpha_{a,b}^{X\rightarrow Y}(i,j)
= 
\frac{
\exp \left(c_{a,b}^{X,Y}(i,j)/\tau_a\right)
}{
\sum_{k=1}^{N_Y}
      \exp \left(c_{a,b}^{X,Y}(i,k)/\tau_a\right)
},
\label{eq_3}
\end{gathered}
\end{equation}
where $N_X$ and $N_Y$ denote the lengths of the two modalities, $\tau_a$ controls the concentration of token-level aggregation, and the reverse similarity score $S_{a,b}^{Y\rightarrow X}$ is computed analogously.

This bidirectional aggregation allows each token in one modality to identify semantically relevant tokens in the other modality. In particular, Video--Description matching encourages visual tokens to capture fine-grained articulatory information, while Video--Text matching preserves the overall linguistic semantics required for translation.

For a mini-batch containing $B$ aligned triplets, matched cross-modal samples are treated as positive pairs, whereas all remaining combinations are treated as negatives. The bidirectional contrastive objective for modality pair $(X,Y)$ is
\begin{equation}
\begin{gathered}
\mathcal{L}_\mathrm{Con}^{X \leftrightarrow  Y}
=
-\frac{1}{2B}
\sum_{a=1}^{B}
\Bigg[
\log
\frac{\exp \left(S_{a,a}^{X\rightarrow Y}/\tau_c\right)}
{ \sum_{b=1}^{B}\exp \left(S_{a,b}^{X\rightarrow Y}/\tau_c\right) }
\\ 
+ 
\log
\frac{\exp \left(S_{a,a}^{Y\rightarrow X}/\tau_c\right)}
{ \sum_{b=1}^{B} \exp \left(S_{a,b}^{Y\rightarrow X}/\tau_c\right) }
\Bigg],
\end{gathered}
\end{equation}
where $\tau_c$ denotes the contrastive temperature. We instantiate this objective for Video--Text and Video--Description alignment, obtaining $\mathcal{L}_{\mathrm{Con}}^{V \leftrightarrow T}$ and $\mathcal{L}_{\mathrm{Con}}^{V \leftrightarrow D}$, respectively.

\paragraph{Conditional Text Generation.}

In addition to cross-modal contrastive alignment, we introduce conditional generation objectives during pre-training following the CoCa-paradigm~\cite{yuCoCaContrastiveCaptioners2022}. Contrastive learning aligns representations across modalities, whereas conditional generation requires that the video and description representations retain sufficient information to produce the target sentence.

Since mBART is a pre-trained encoder-decoder architecture explicitly designed for text generation, we adopt its decoder component rather than training a decoder from scratch to perform translation. 
It takes $I_{*} \in \{I_V, I_D \}$ as the encoder-side context and autoregressively generates the target sentence $T$, and the corresponding generation objective is:
\begin{equation}\label{eq_ce}
\mathcal{L}_{\mathrm{Gen}}^{X \rightarrow  T}
= 
-\sum_{u=1}^{U} \log p\left( t_u \mid t_{<u},I_{X} \right).
\end{equation}
The visual branch $p\left( t_u \mid t_{<u}, I_{V} \right)$ learns to translate sign videos directly, whereas the description branch $p\left( t_u \mid t_{<u}, I_{D} \right)$ learns an action-aware mapping from fine-grained action descriptions to target sentences.

\paragraph{Joint Pre-Training Objective.}

The overall pre-training objective jointly optimizes cross-modal representation alignment and conditional text generation:
\begin{equation}
\mathcal{L}_{\text{VLP}}=
\underset{Contrastive}{
\underbrace{\mathcal{L}^{V\leftrightarrow T} 
+ 
\lambda \mathcal{L}^{V\leftrightarrow D}}
}
+
\underset{Generative}{\underbrace{\mathcal{L}^{V\rightarrow T}
+
\lambda \mathcal{L}^{D\rightarrow T}}},
\label{eq}
\end{equation}
where $\lambda$ weights the description-related enhancement.

The contrastive objectives encourage semantic alignment across modalities, while the generation objectives retain information directly relevant to target-sentence prediction. 
The joint optimization enables fine-grained action semantics and sentence-level linguistic semantics to complement each other during vision-language pre-training.

\subsection{SLT Fine-Tuning}\label{sec_slt_finetuning}

After vision-language pre-training, we jointly fine-tune the sign-to-text and description-to-text branches for SLT. The two branches retain the conditional generation objectives defined in Eq.~\eqref{eq_ce}. Since the fine-grained descriptions explicitly characterize the visual realization of sign actions, the description branch provides action-semantic guidance for the visual translation branch.

Although the two branches predict the same target sentence, their encoder-side inputs provide different levels of action information. We transfer action-semantic knowledge from the description branch to the visual branch by minimizing the discrepancy between their token-level predictive distributions:

\begin{equation}
\mathcal{L}_{\mathrm{KL}}
=
\sum_{u=1}^{U}KL \left( p \left( t_u \mid t_{<u}, I_{D} \right) || p \left( t_u \mid t_{<u}, I_{V} \right) \right).
\end{equation}
This regularization encourages the visual branch to reproduce the action-aware semantic preferences provided by the description branch.

\subsection{Cross-Lingual Transferability}\label{sec_cl_transfer}

The explicit fine-grained action descriptions in \cslfind{} are available only for CSL-Daily. To transfer the learned action-semantic knowledge to datasets without such annotations, we retain the Video--Description alignment learned during VLP and use it to derive description-semantic representations directly from target-domain sign videos, without generating textual descriptions using an MLLM.

Specifically, during source-domain pre-training on \cslfind{}, the visual encoder and modality projection are explicitly optimized to align sign videos with their corresponding fine-grained action descriptions. For cross-lingual transfer, we retain this Video--Description aligned pathway while excluding the source-domain Video--Text alignment objective, thereby reducing dependence on CSL-Daily-specific linguistic semantics.
Let $\mathcal{T} = \{ \left( V^{\mathrm{tar}}, T^{\mathrm{tar}} \right) \}$ denote a target SLT dataset without fine-grained action descriptions, such as PHOENIX14T~\cite{camgoz2018nslt} or OpenASL~\cite{shi2022openasl}. 
Given a target-domain sign video $V^{\mathrm{tar}}$, its visual representation is extracted and then projected into the description-semantic space:
\begin{equation}
I_V^{\mathrm{tar}} = \psi_{\mathrm{V}} \left( V^{\mathrm{tar}} \right),
I_V^{\mathrm{tar}'} = \psi'_{\mathrm{V}} \left( V^{\mathrm{tar}} \right),
Z_D' = \phi_{\mathrm{V}\rightarrow\mathrm{D}}' \left( I_V^{\mathrm{tar}'} \right)
\end{equation}
where $\psi_{\mathrm{V}}'$ denotes the transferred Video--Description-aligned visual encoder trained on \cslfind{}, $\phi_{\mathrm{V}\rightarrow\mathrm{D}}'$ is the modality projection learned through Video--Description alignment, both pre-trained on \cslfind{}. 
We regard $Z_D'$ as a pseudo-description representation because it captures description-related action semantics directly from the target video without requiring an explicit textual description.

Since $\psi'_{\mathrm{V}}$ and $\phi_{\mathrm{V}\rightarrow\mathrm{D}}'$ have been optimized against manually annotated fine-grained descriptions, $Z_D'$ encodes articulatory information such as hand-shape, orientation, movement, and signing location. 
During cross-lingual transferability, the visual representation $I_V^{\mathrm{tar}}$, the pseudo-description representation $I_V^{\mathrm{tar}'}$, and corresponding $Z_D'$ are supplied to the VLP and SLT fine-tuning stages, respectively.

\begin{table}[t]
\centering
\small
\setlength{\tabcolsep}{3.5pt}
\begin{tabular}{lccccc}
\toprule
\textbf{Method} & \textbf{R} & \textbf{B1} & \textbf{B2} & \textbf{B3} & \textbf{B4} \\
\midrule
\multicolumn{6}{l}{\textit{\textbf{Gloss-based Methods}}} \\
SignBT~\shortcite{zhou2021signbt} & 49.31 & 51.42 & 37.26 & 27.76 & 21.34 \\
MMTLB~\shortcite{chen2022mmtlb} & 53.25 & 53.31 & 40.41 & 30.87 & 23.92 \\
TS-SLT~\shortcite{chen2022ts-slt} & \underline{55.72} & \underline{55.44} & \underline{42.59} & \underline{32.87} & \underline{25.79} \\
CV-SLT~\shortcite{zhao2024cv-slt} & \textbf{57.06} & \textbf{58.29} &  \textbf{45.15} & \textbf{35.77} & \textbf{28.94} \\ 

\midrule
\multicolumn{6}{l}{\textit{\textbf{Gloss-free Methods}}} \\

GFSLT-VLP~\shortcite{zhou2023gloss} & 36.44 & 39.37 & 24.93 & 16.26 & 11.00 \\
Sign2GPT~\shortcite{wong2024sign2gpt} & 42.36 & 41.75 & 28.73 & 20.60 & 15.40 \\
SignLLM~\shortcite{gong2024signllm} & 39.91 & 39.55 & 28.13 & 20.07 & 15.75 \\
SignCL~\shortcite{yeImprovingGlossfreeSign2024} & 
48.92 & 47.47 & 32.53 &  22.62 &  16.16 \\
SpaMo~\citeyear{hwangEfficientGlossFreeSign2025} & 47.46 & 48.90 & 36.90 & 26.78 & 20.55 \\
MMSLT\ding{80}~\shortcite{kim2025mmslt} & 48.92 & 49.87 & 36.37 & 27.29 & 21.11 \\
BeyondGls\ding{80}~\shortcite{asasi2025beyond} & \textbf{53.46} & \underline{53.12} & 38.63 & 27.82 & 21.53 \\
C$^{2}$RL~\shortcite{chen2025c2rl} & 48.21 & 49.32 & 36.28 & 27.54 & 21.61 \\
VSLT~\shortcite{zhaoVariationalSignLanguage2026} & 48.07 & 48.98 & 36.34 & 27.87 & 21.97 \\
SCL-SLT~\shortcite{laiSelectiveContrastiveLearning2026a} & 51.08 & 52.81 & \underline{39.28} & \underline{29.82} & \underline{23.25} \\
{\color[HTML]{9B9B9B}LLaVA\ding{170}~\shortcite{liangLLaVASLTVisualLanguage2024a}} & {\color[HTML]{9B9B9B}56.21} & {\color[HTML]{9B9B9B}56.38} & {\color[HTML]{9B9B9B}42.76} & {\color[HTML]{9B9B9B}32.43} & {\color[HTML]{9B9B9B}25.23} \\
{\color[HTML]{9B9B9B}Uni-Sign\ding{171}~\shortcite{liUniSignUnifiedSign2025}} & {\color[HTML]{9B9B9B}56.51} & {\color[HTML]{9B9B9B}55.08} & {\color[HTML]{9B9B9B}42.14} & {\color[HTML]{9B9B9B}32.98} & {\color[HTML]{9B9B9B}26.36} \\ 
{\color[HTML]{9B9B9B}Geo-Sign\ding{171}~\shortcite{fishGeoSignHyperbolicContrastive2025}} & {\color[HTML]{9B9B9B} 57.95} & {\color[HTML]{9B9B9B} 55.89} & {\color[HTML]{9B9B9B}-} & {\color[HTML]{9B9B9B}-} & {\color[HTML]{9B9B9B} 27.42} \\
\midrule
Baseline & 48.34 & 49.67 &36.32 & 27.10 & 20.70 \\
\findslt{}~(ours) & \underline{51.67$^\ddag$} & \textbf{53.14$^\ddag$} & \textbf{39.60$^\ddag$} & \textbf{30.05$^\ddag$} & \textbf{23.51$^\ddag$} \\
\bottomrule
\end{tabular}%
\caption{
Results on the \textbf{CSL-Daily} dataset. B-$n$ denotes BLEU-$n$, and R denotes ROUGE. 
{\color[HTML]{9B9B9B}\ding{170}} and {\color[HTML]{9B9B9B}\ding{171}} indicate pre-training on additional CSL data, i.e, CSL-400h~\cite{liangLLaVASLTVisualLanguage2024a} and CSL-News~\cite{liUniSignUnifiedSign2025}, respectively. 
Methods enhanced with MLLM-generated descriptions are marked with \ding{80}. 
$\dag$ and $\ddag$ indicate the improvement over baseline is statistically significant ($p<0.05$ and $p<0.01$), estimated by bootstrap sampling \cite{koehnStatisticalSignificanceTests2004}.
} 
\label{tab_csl_daily_results}
\end{table}

\section{Experiments}
\subsection{Experiments Settings}
\paragraph{Datasets.}
CSL-Daily~\cite{zhou2021signbt} is used as the primary dataset, on which we construct fine-grained action descriptions and evaluate \findslt{} under explicit description supervision. PHOENIX14T~\cite{camgoz2018nslt} and OpenASL~\cite{shi2022openasl}, covering German and American Sign Language, respectively, are used to evaluate the cross-dataset and cross-lingual transferability of \cslfind{}. The details of the datasets are provided in Appendix~C.1.

\paragraph{Evaluation Metrics.}
Following prior works~\cite{camgoz2018nslt, camgoz2020slrt, zhou2023gloss}, ROUGE~\cite{linROUGEPackageAutomatic2004a} and BLEU~\cite{papineniBleuMethodAutomatic2002a} are used to evaluate translation quality, where higher scores indicate better performance.

\paragraph{Implementation.}
Videos are resized to $256\times256$, cropped to $224\times224$, and temporally sampled at a ratio of $0.25$. 

The visual encoder comprises a ResNet-18~\cite{heDeepResidualLearning2016}, a 1-D CNN, and a mBART-large encoder. 
The textual encoder is a frozen mBART-large encoder.
During VLP, $\lambda$ is set to 0.5, $\tau_{a}$ and $\tau_{c}$ are set to 0.07~\cite{chengCiCoDomainAwareSign2023}, with learning rate of $1\times10^{-2}$.
During fine-tuning, the learning rate is $2\times10^{-2}$, and the KL  regularization temperature $\gamma$ is set to $2.0$. 
Both stages are trained using Adam for 80 epochs, with a batch size of 16 on 4 × 3090 GPUs. 
Further details and hyper-parameter selections for $\lambda$ and $\gamma$ are provided in Appendix~C.2.

\subsection{Main Results}

\begin{table}[t]
\centering
\small
\setlength{\tabcolsep}{3.4pt}
\begin{tabular}{lccccc}
\toprule
\textbf{Method} & \textbf{R} & \textbf{B1} & \textbf{B2} & \textbf{B3} & \textbf{B4} \\
\midrule
\multicolumn{6}{l}{\textit{\textbf{Gloss-based Methods}}} \\
SignBT~\shortcite{zhou2021signbt} &49.54 & 50.80 & 37.75 & 29.72 & 24.32 \\
MMTLB~\shortcite{chen2022mmtlb} &52.65 & 53.97 & 41.75 & 33.84 & 28.39 \\
TS-SLT~\shortcite{chen2022ts-slt} & \underline{53.48} & \textbf{54.90} & \underline{42.43} & \underline{34.46} & \underline{28.95} \\
CV-SLT~\shortcite{zhao2024cv-slt} & \textbf{54.33} & \underline{54.88} & \textbf{42.68} & \textbf{34.79} & \textbf{29.27} \\

\midrule
\multicolumn{6}{l}{\textit{\textbf{Gloss-free Methods}}} \\

GFSLT-VLP~\shortcite{zhou2023gloss} & 42.49 & 43.71 & 33.18 & 26.11 & 21.44 \\
Sign2GPT~\shortcite{wong2024sign2gpt} & 48.90 & 49.54 & 35.96 & 28.83 & 22.52 \\
SignCL~\shortcite{yeImprovingGlossfreeSign2024} & 49.04 & 49.76 & 36.85 & 29.97 & 22.74 \\
SignLLM~\shortcite{gong2024signllm} & 44.49 & 45.21 & 34.78 & 28.05 & 23.40 \\
LLaVA~\citeyear{liangLLaVASLTVisualLanguage2024a} & 50.44 & 51.20 & 37.51 & 29.39 & 23.43 \\
SpaMo~\shortcite{hwangEfficientGlossFreeSign2025} & 46.57 & 49.80 & 37.32 & 29.50 & 24.32 \\
BeyondGls\ding{80}~\shortcite{asasi2025beyond} & \textbf{52.89} & 52.38 & 38.57 & 30.74 & 25.49 \\
MMSLT\ding{80}~\shortcite{kim2025mmslt} & 47.97 & 48.92 & 38.12 & 30.79 & 25.73 \\
C$^{2}$RL~\shortcite{chen2025c2rl} & 50.96 & \textbf{52.81} &  \underline{40.20} & \underline{32.20} & 26.75 \\
SCL-SLT~\shortcite{laiSelectiveContrastiveLearning2026a} & 47.02 & 48.72 & 38.19 & 31.04 & 26.00 \\
VSLT~\shortcite{zhaoVariationalSignLanguage2026} & 49.94 & 51.33 & 39.18 & 31.79 & \underline{26.83} \\

\midrule
Baseline & 46.13 & 47.40 & 37.09 & 29.92 & 25.01 \\
\findslt{}~(ours) & \underline{51.54$^\ddag$} & \underline{52.79$^\ddag$}  & \textbf{40.43$^\ddag$}  & \textbf{32.74$^\ddag$}  & \textbf{27.62$^\ddag$} \\
\bottomrule
\end{tabular}%
\caption{
Results on the \textbf{Phoenix14T} dataset.
}
\label{tab_phoenix_results}
\end{table}

\begin{table}[t]
\centering
\small
\setlength{\tabcolsep}{3.4pt}
\begin{tabular}{lccccc}
\toprule
\textbf{Method} & \textbf{R} & \textbf{B1} & \textbf{B2} & \textbf{B3} & \textbf{B4} \\
\midrule
Conv-GRU~\shortcite{camgoz2018nslt} & 16.10 & 16.11 & \phantom{0}8.85 & \phantom{0}6.18 & \phantom{0}4.58 \\
GloFE-VN~\shortcite{shi2022openasl} & 21.75 & 21.56 & 12.74 & \phantom{0}9.05 & \phantom{0}7.06 \\
I3D-Trans~\shortcite{shi2022openasl} & 18.64 & 18.31 & 10.15 & \phantom{0}7.19 & \phantom{0}5.66 \\
OpenASL~\shortcite{shi2022openasl} & 21.02 & 20.92 & 12.08 & \phantom{0}8.59 & \phantom{0}6.72 \\
C$^{2}$RL~\shortcite{chen2025c2rl} & {31.36} & {31.46} & {21.85} & {16.58} & {13.21} \\
DACL~\shortcite{laiIntheWildGlossFreeSign2026} & \underline{34.03} & \underline{44.34} & \underline{30.82} & \underline{23.45} & \underline{18.60} \\
{\color[HTML]{9B9B9B}Uni-Sign\ding{169}~\shortcite{liUniSignUnifiedSign2025}} & {\color[HTML]{9B9B9B} 43.22} & {\color[HTML]{9B9B9B} 49.35} & {\color[HTML]{9B9B9B} 36.32} & {\color[HTML]{9B9B9B} 28.55} & {\color[HTML]{9B9B9B} 23.14} \\
{\color[HTML]{9B9B9B} SHuBERT\ding{169}~\shortcite{gueuwouSHuBERTSelfSupervisedSign2025}} & {\color[HTML]{9B9B9B}-} & {\color[HTML]{9B9B9B}-} & {\color[HTML]{9B9B9B}-} & {\color[HTML]{9B9B9B}-} & {\color[HTML]{9B9B9B}23.20} \\ 
\midrule
Baseline & 30.86 & 40.09 & 26.58 & 19.47 & 14.92 \\    
\findslt{}~(ours) &  \textbf{36.39$^\ddag$} & \textbf{46.00$^\ddag$} & \textbf{32.42$^\ddag$} & \textbf{24.84$^\ddag$} & \textbf{19.77$^\ddag$} \\
\bottomrule
\end{tabular}%
\caption{
Results on the \textbf{OpenASL} dataset.
{\color[HTML]{9B9B9B}\ding{169}} indicates pre-training on YouTube-ASL~\cite{uthusYouTubeASLLargeScaleOpenDomain2023}. 
}
\label{tab_OpenASL_results}
\end{table}

\paragraph{Results on CSL-Daily.}\label{sec_exp_csl_daily_results}
As shown in Table~\ref{tab_csl_daily_results}, \findslt{} consistently outperforms the baseline (the baseline is established by removing all description enhancements), improving ROUGE from 48.34 to 51.67 and BLEU-4 from 20.70 to 23.51. The gains are statistically significant across all metrics, confirming the effectiveness of fine-grained action descriptions. Among gloss-free methods without additional sign-language pre-training data, \findslt{} achieves the best BLEU-4 results and outperforms MLLM-description-based MMSLT and BeyondGls by 2.40 and 1.98 BLEU-4 points, respectively. These results demonstrate the advantage of manually curated articulatory descriptions over coarse or potentially inaccurate automatically generated descriptions.

\paragraph{Cross-Lingual Transferability.}\label{sec_exp_transfer}

Tables~\ref{tab_phoenix_results} and~\ref{tab_OpenASL_results} evaluate transferring the action-semantic knowledge learned from \cslfind{} to datasets without action descriptions. On PHOENIX14T, \findslt{} improves the baseline from 46.13 to 51.54 in ROUGE and from 25.01 to 27.62 in BLEU-4, achieving the best BLEU-4 results among gloss-free methods. On OpenASL, it raises ROUGE from 30.86 to 36.39 and BLEU-4 from 14.92 to 19.77. Excluding methods using additional YouTube-ASL data, \findslt{} achieves the strongest overall performance, demonstrating robust transfer across datasets, sign languages, and recording conditions. 

Additional experiments on transfer are provided in Appendix~C.3.

\subsection{Ablation Studies}\label{sec:ablation}

We conduct comprehensive ablation studies to evaluate the effectiveness of the introduced \cslfind{} and the proposed \findslt{} framework.  
Unless otherwise stated, ablations are conducted on CSL-Daily by default.

\paragraph{Study on different training objectives during VLP.}

\begin{table}[t]
\centering
\small
\setlength{\tabcolsep}{3.0 pt}
\begin{tabular}{c|cccc|ccccc}
\toprule
& $\mathcal{L}_{\mathrm{Con}}^{V \leftrightarrow T}$ 
& $\mathcal{L}_{\mathrm{Con}}^{V \leftrightarrow D}$ 
& $\mathcal{L}_{\mathrm{Gen}}^{V \rightarrow T}$ 
& $\mathcal{L}_{\mathrm{Gen}}^{D \rightarrow T}$ 
& \textbf{R} & \textbf{B1} & \textbf{B4} \\
\midrule
1. & \checkmark & -- & -- & -- & 41.63 & 42.11 & 16.12 \\
2. & \checkmark & \checkmark & -- & -- & 43.08 & 44.01 & 18.43 \\
3. & \checkmark & -- & \checkmark & -- & 48.34 & 49.67 & 20.70 \\
4. & \checkmark & \checkmark & \checkmark & -- & 50.22 & 50.78 & 22.47 \\
5. & \checkmark & \checkmark & \checkmark & \checkmark & 51.34 & 52.01 & 22.85 \\
\bottomrule
\end{tabular}%
\caption{Study on different training objectives during VLP.}
\label{tab:loss_ablation}
\end{table}

Table~\ref{tab:loss_ablation} examines the VLP objectives. Adding Video--Description contrastive alignment to Video--Text alignment raises BLEU-4 from 16.12 to 18.43, confirming that fine-grained descriptions provide complementary action-semantic supervision. 
Video-to-text generation yields a larger gain (20.70), validating joint learning of cross-modal alignment and translation-oriented representations. 
Combining both improves BLEU-4 to 22.47, and adding description-to-text generation achieves the best result (22.85), demonstrating that explicitly modeling the mapping from action descriptions to target sentences strengthens transfer of fine-grained semantics to the visual branch.

\paragraph{Study on description quality from diverse sources.}

\begin{table}[t]
\centering
\small
\setlength{\tabcolsep}{4.0pt}
\begin{tabular}{lcc}
\toprule
Description Source & \textbf{CSL-Daily} & \textbf{Phoenix14T} \\ 
\midrule
LLaVA-OneVison-0.5B~\shortcite{liLLaVAOneVisionEasyVisual2024a} & \phantom{0}3.45 & \phantom{0}6.53 \\
LLaVA-OneVison7B~\shortcite{liLLaVAOneVisionEasyVisual2024a} & \phantom{0}6.78 & \phantom{0}8.99 \\
LLaVA-NeXT-7B~\shortcite{liLLaVANeXTInterleaveTacklingMultiimage2024} & \phantom{0}2.62 & \phantom{0}5.76 \\
InternVL2-8B~\shortcite{chenInternVLScalingVision2024} & \phantom{0}5.56 & \phantom{0}5.93 \\
Qwen2VL-8B~\shortcite{wangQwen2VLEnhancingVisionLanguage2024} & \phantom{0}7.62 & \phantom{0}6.40 \\
Pixtral-12B~\shortcite{agrawalPixtral12B2024} & \phantom{0}7.53 & \phantom{0}6.35 \\ 
\midrule
\cslfind{}~(ours) & 24.25 & 10.25 \\
\bottomrule
\end{tabular}
\caption{Study on description quality from diverse sources.}
\label{table_D2T}
\end{table}

To further isolate the quality of the description, we map all action-semantic inputs to the target sentences using the same mBART-based framework. On CSL-Daily, \cslfind{} achieves 24.25 BLEU-4, outperforming the best MLLM-generated descriptions by 16.63 points and demonstrating the stronger translation utility of fine-grained articulatory annotations. On PHOENIX14T, the transferred pseudo-description representation reaches 10.25 BLEU-4, exceeding the strongest MLLM source by 1.26 points and confirming that the learned Video--Description alignment transfers useful action semantics across datasets and sign languages.

\paragraph{Study on effectiveness of KL at different stages.}
\begin{table}[t]
\centering
\small
\setlength{\tabcolsep}{5.0pt}
\begin{tabular}{c|cc|ccccc}
\toprule
& \textbf{VLP} & \textbf{SFT} & \textbf{R} & \textbf{B1} & \textbf{B2} & \textbf{B3} & \textbf{B4}  \\
\midrule
1. & -- & -- & 51.34 & 52.01 & 38.12 & 28.98 & 22.85 \\
2. & \checkmark & -- & 49.14 & 50.20 & 37.35 & 28.32 & 22.00 \\
3. & -- & \checkmark & 51.67 & 53.14 & 39.60 & 30.05 & 23.51 \\
4. & \checkmark & \checkmark & 51.61 & 52.95 & 39.37 & 29.71 & 23.00 \\
\bottomrule
\end{tabular}
\caption{Study on KL regularization at different stages.}
\label{tab:csl_kl_stage}
\end{table}

Table~\ref{tab:csl_kl_stage} investigates the KL regularization timing. 
Without KL, BLEU-4 is 22.85. KL during VLP alone hurts performance (22.00), suggesting representation-level distribution alignment offers limited benefit. In contrast, KL during SFT boosts BLEU-4 to 23.51 and improves all metrics, confirming that description-guided knowledge transfer works best after both branches are adapted to translation. Applying KL in both stages nears SFT-only performance without further gain, indicating SFT is the optimal stage for transferring action-semantic knowledge from descriptions to sign videos.

\paragraph{Study on the two-stage design of \findslt{}.}

\begin{table}[t]
\centering
\small
\setlength{\tabcolsep}{6.0pt}
\begin{tabular}{lccccc} 
\toprule
\textbf{Method} & \textbf{R} & \textbf{B1} & \textbf{B2} & \textbf{B3} & \textbf{B4}  \\
\midrule
VLP Only & 46.37 & 48.11 & 34.60 & 25.59 & 19.57 \\
\quad + SFT  & 48.34 & 49.67 & 36.32 & 27.10 & 20.70 \\
\midrule
\findslt{} & 37.64 & 39.03 & 25.93 & 17.59 & 12.35 \\
\quad + SFT &51.67 & 53.14&39.60 &30.05 &23.51 \\
\bottomrule
\end{tabular}
\caption{Study on the two stage design of VLP and SFT.}
\label{tab_ab_sft}
\end{table}

Table~\ref{tab_ab_sft} evaluates SLT fine-tuning after VLP. For the baseline, SFT lifts BLEU-4 from 19.57 to 20.70, confirming task-specific optimization remains beneficial post-pretraining. For \findslt{}, the gain is larger, with BLEU-4 rising from 12.35 to 23.51. 
The VLP-only configuration in \findslt{} does not directly optimize the translation objective after introducing the description branch, resulting in limited translation performance before SFT adaptation.
SFT subsequently converts these learned correspondences into translation gains through joint Video-to-Text and Description-to-Text generation, confirming that the two stages serve complementary roles.

\section{Conclusion}

In this work, we emphasize fine-grained action understanding as a fundamental component of gloss-free sign language translation and introduce \cslfind{}, a manually curated Chinese Sign Language dataset featuring fine-grained natural-language action descriptions. Building on these annotations, we propose \findslt{}, which jointly models sign videos, action descriptions, and target sentences through contrastive--generation pre-training and description-guided SLT fine-tuning. 
Experiments on CSL-Daily demonstrate that fine-grained action descriptions consistently improve translation performance.  Moreover, the learned Video--Description alignment can be transferred to PHOENIX14T and OpenASL without target-domain action descriptions, demonstrating that the acquired action-semantic knowledge generalizes across datasets and sign languages.

\section*{Acknowledgments}
We are grateful for the efforts and time of the reviewers and the committee. 
This work was supported in part by the National Natural Science Foundation of China under Grant 62476232, Grant 62076211, and in part by First Batch of Projects for the 2025 ``Intergovernmental International Science, Technology and Innovation Cooperation'' of the National Key Research and Development Program of China under Grant 2025YFE0121700.

\bibliography{aaai2027}

\appendix

\section*{Appendix}
\section{Related Work}

\subsection{Gloss-free SLT}
Gloss-free Sign Language Translation (SLT) directly translates sign language videos into spoken-language text without relying on intermediate gloss annotations.

Early studies mainly explored how to compensate for the absence of explicit gloss-level supervision. 

GASLT~\cite{yin2023gaslt}, for example, introduces gloss attention to capture local semantics.

Subsequently, contrastive learning has also been widely explored in gloss-free SLT. GloFE~\cite{lin2023gloss} performs concept-level contrastive alignment, while SignCL~\cite{yeImprovingGlossfreeSign2024} learns more discriminative sign representations through self-supervised contrastive learning. Other methods~\cite{zhou2023gloss, chen2025c2rl,laiSelectiveContrastiveLearning2026a} adopt CLIP-style vision–language pretraining.

Another line of work exploits pseudo-gloss supervision and pretrained large language models (LLMs).
Sign2GPT~\cite{wong2024sign2gpt} combines pseudo-gloss supervision with lightweight model adaptation, while PGG-SLT~\cite{guo2025bridging} and VAP~\cite{jiao2024vap} focus on pseudo-gloss supervision.

FLa-LLM~\cite{chen2024fla-llm}, SignLLM~\cite{gong2024signllm} and SpaMo~\cite{hwangEfficientGlossFreeSign2025} adopt different strategies to connect sign representations with pretrained language models.
In addition, LLaVA-SLT~\cite{liangLLaVASLTVisualLanguage2024a}, Uni-Sign~\cite{liUniSignUnifiedSign2025} and Geo-Sign~\cite{fishGeoSignHyperbolicContrastive2025} further improve gloss-free SLT by leveraging additional sign language data for pretraining or adaptation..

More recently, multi-modal large language models (MLLMs) have been used to generate textual descriptions of sign videos as auxiliary action supervision~\cite{asasi2025beyond,kim2025mmslt}.

Despite these advances, existing methods still lack reliable and explicit supervision for fine-grained articulatory semantics.

In contrast, our method introduces manually annotated fine-grained action descriptions that characterize key sign attributes, thereby providing reliable and structured action-semantic supervision for gloss-free SLT.

\subsection{Vision-Language Pretraining}
Vision-language pretraining (VLP) learns transferable cross-modal representations from large-scale video-text pairs~\cite{radford2021CLIP,li2021ALBEF,li2022BLIP}. Representative approaches establish video-text correspondence through contrastive learning~\cite{radford2021CLIP,li2021ALBEF}, cross-modal fusion~\cite{li2021ALBEF,vibert2019}, and generative objectives~\cite{bao2022vlbeit,li2022BLIP}. 

This paradigm has also been extended to video-language pretraining, where temporal modeling is introduced to align dynamic visual content with textual semantics~\cite{sun2019VideoBERT,bain2022frozen}.

In gloss-free SLT, GFSLT-VLP~\cite{zhou2023gloss} first introduces the VLP paradigm to learn language-informed sign representations. Subsequent studies~\cite{jiao2024vap, liUniSignUnifiedSign2025,liangLLaVASLTVisualLanguage2024a,laiSelectiveContrastiveLearning2026a} further adopt VLP for sign representation learning. 
However, existing VLP-based methods are still predominantly trained with sentence-level video-text supervision. Building upon this paradigm, our method complements sentence-level textual supervision with human-annotated action descriptions, providing additional fine-grained semantic guidance for learning sign representations.

\subsection{Action Understanding Enhanced SLT}
Accurate Sign Language Translation requires recognizing linguistically meaningful articulatory cues, including hand-shape, palm orientation, movement trajectory, signing location and non-manual cues. Existing studies have mainly enhanced the visual modeling of these cues through action knowledge transfer, body-part-aware representations, and spatiotemporal modeling.
MMTLB~\cite{chen2022mmtlb} transfers knowledge from large-scale human action recognition datasets. STMC-Transformer~\cite{yin2020better}, TwoStream-SLT~\cite{chen2022ts-slt}, CorrNet+~\cite{hu2024corrnet+}, MSKA-SLT~\cite{guan2025mska},VAP~\cite{jiao2024vap}, Uni-Sign~\cite{liUniSignUnifiedSign2025} and SignMusketeers~\cite{gueuwou2025signmusketeers} exploit complementary cues from RGB frames, keypoints, body regions, and cross-frame trajectories. 

SpaMo~\cite{hwangEfficientGlossFreeSign2025} represents signs through spatial configurations and motion dynamics.

A more recent line of work introduces textual action descriptions to provide explicit semantic guidance. MMSLT~\cite{kim2025mmslt} uses descriptions generated by a general-purpose image-based MLLM, while

BeyondGloss~\cite{asasi2025beyond}
incorporates hand-centric textual descriptions that characterize temporal variations in hand movements.
These studies demonstrate the potential of action-level textual information for sign understanding. 
However, MLLM-generated descriptions may struggle to consistently and precisely characterize fine-grained articulatory attributes~\cite{zhao2026cnsl}.

In contrast, our method employs manually annotated fine-grained action descriptions, thereby providing more reliable and structured semantic supervision.

\begin{figure*}[t]
    \centering
    \includegraphics[width=\linewidth]{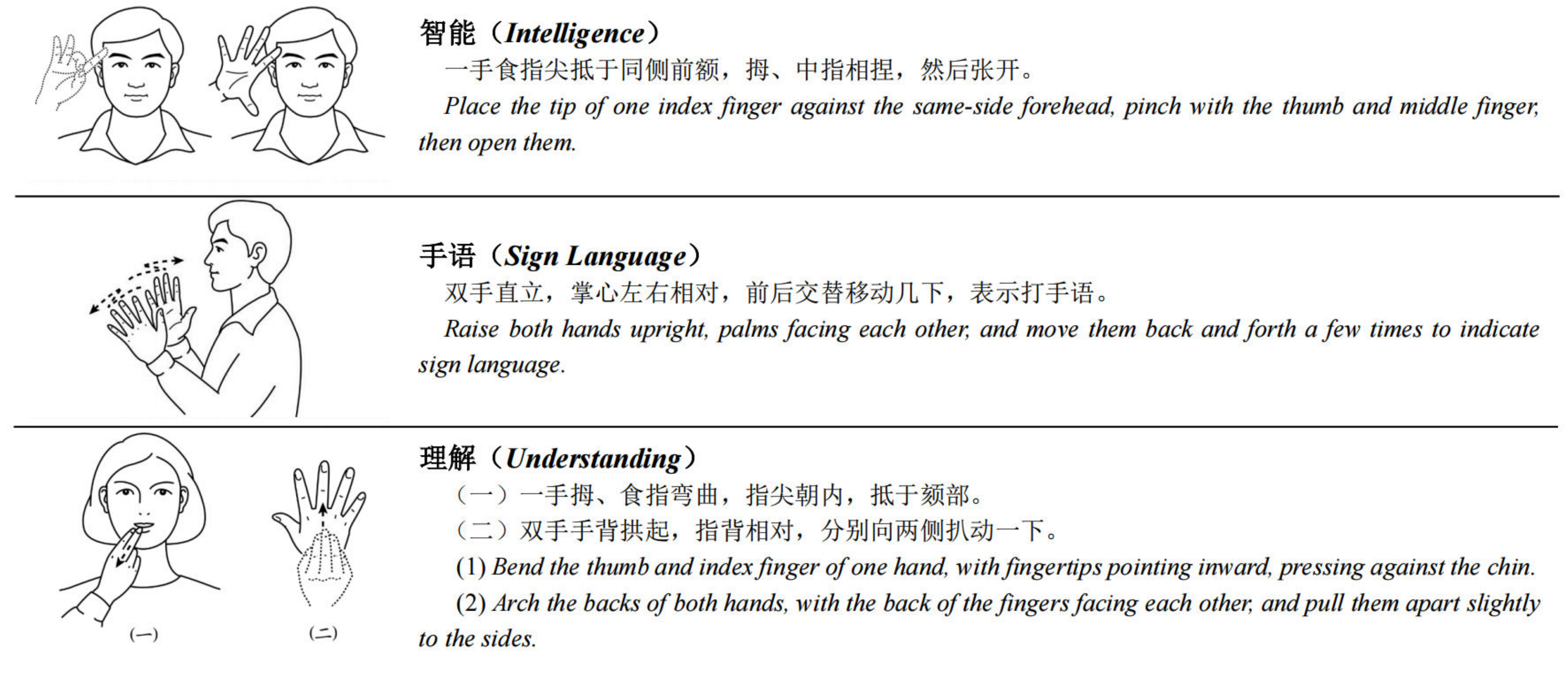}
    \caption{Examples from CNSL, with each containing an illustrative image and a corresponding textual description. For each gloss in CSL-Daily, CNSL provides standardized action descriptions for CSL sign entries at the word level, guiding our terminology, granularity, and descriptive structure.}
    \label{fig_CNSL_cases}
\end{figure*}

\section{\cslfind{}}
\subsection{CNSL}

The \textit{National Common Sign Language} (CNSL)\footnote{\url{http://www.moe.gov.cn/jyb_sjzl/ziliao/A19/201404/t20140422_167548.html}}~\cite{cnsl_common, cnsl_full} standards provide authoritative references for the standardized use and description of Chinese Sign Language. Among them, the \textit{National Common Sign Language Vocabulary} was approved by the China Disabled Persons' Federation, the Ministry of Education, and the State Language Commission, released in March 2018, and implemented in July 2018. It contains 5,668 commonly used signs selected from daily communication and educational settings, and specifies their standardized articulations. The standard also preserves multiple accepted realizations when the same lexical meaning can be expressed by different sign forms, providing a systematic reference for describing sign actions. Figure~\ref{fig_CNSL_cases} shows typical examples from CNSL.

Complementing the lexical standard, the \textit{Chinese Manual Alphabet Scheme}\footnote{\url{http://www.moe.gov.cn/jyb_sjzl/ziliao/A19/201404/t20140422_167548.html}}~\cite{cnsl_alphabet} standardizes the manual representation of Chinese phonetic alphabet units. It specifies hand-shape, location, orientation, and movement for the 26 letters in the Chinese Pinyin system and four additional letter combinations, i.e., ZH, CH, SH, and NG. It further defines usage conventions such as signing hand, spatial position, viewing perspective, and the tracing of tone or syllable-separation marks in the air. These specifications provide explicit articulatory references for manual-alphabet and finger-spelling that differ from conventional lexical signs.

In \cslfind{}, these CNSL resources jointly serve as the primary reference for annotation terminology, granularity, and descriptive conventions. For lexical signs covered by CNSL, standardized action descriptions are used as direct references and verified against the corresponding CSL-Daily videos; uncovered signs are described following related entries and established descriptive patterns. The manual-alphabet standard further guides the annotation of fingerspelling, manual alphabet, and related air-tracing articulations. Together, these resources enable \cslfind{} to maintain consistent and linguistically grounded descriptions of both lexical signs and distinctive manual forms.

\begin{table}[t]
\centering
\setlength{\tabcolsep}{6.0pt}
\begin{tabular}{lcccc}
\toprule
\multirow{2}{*}{Dataset} & \multicolumn{4}{c}{Instance of Videos.} \\
\cmidrule(lr){2-5} 
& \textbf{1} & \textbf{2} & \textbf{3} & \textbf{$\geq$ 4} \\
\midrule
Phoenix14T & 6,811 & 21 & 5 & 16 \\
CSL-Daily  & 45 & 1,480 & 4,850 & 203 \\
\bottomrule
\end{tabular}

\caption{
Distribution of unique target sentences according to the number of associated video instances. All but 45 target sentences in CSL-Daily are associated with multiple independently recorded videos, whereas only 42 target sentences in Phoenix14T have more than one video instance.
}
\label{tab_multi_instance_statistics}
\end{table} 

\subsection{Multi-Instance Structure}

Table~\ref{tab_multi_instance_statistics} compares the multi-instance structures of CSL-Daily and Phoenix14T. In CSL-Daily, all but 45 unique target sentences are associated with at least two independently recorded videos, providing multiple visual realizations of the same linguistic content. In contrast, Phoenix14T contains only 42 target sentences with multiple video instances. This structure makes CSL-Daily particularly suitable for cross-video comparison, allowing annotators to identify stable articulatory attributes and reduce the influence of signer-specific variation or ambiguous observations.

\subsection{Annotation Statistics and Quality Control}
\label{app_annotation_quality}

Table~\ref{tab:cslfind_statistics} summarizes the annotation statistics of \cslfind{}. 
The dataset contains 20,654 annotated videos associated with 6,308 unique target sentences and a vocabulary of 2,000 distinct glosses.

Among these glosses, 1,005 have corresponding entries in CNSL, whereas the remaining 995 are not directly covered. 
This partial overlap reflects differences between the regional sign usage represented in CSL-Daily and the standardized vocabulary documented in CNSL~\cite{zhao2026cnsl}. 
For CNSL-covered glosses, we adopt the official action descriptions after verifying their consistency with the corresponding video realizations. 
For uncovered glosses, annotators first construct descriptions from cross-video visual evidence and subsequently normalize their terminology, granularity, and structure by referring to semantically or articulatorily related CNSL entries. 
Thus, CNSL serves as a descriptive reference rather than a substitute for visual annotation.

\begin{table}[t]
\centering
\setlength{\tabcolsep}{6.0pt}
\begin{tabular}{lr}
\toprule
\textbf{Statistic} & \textbf{Value} \\
\midrule
Number of annotated videos & 20,654 \\
Number of unique target sentences & 6,308 \\
Number of distinct glosses & 2,000 \\
CNSL-covered glosses & 1,005 \\
CNSL-uncovered glosses & 995 \\
Average gloss-sequence length & 7.65 \\
Average description length & 35.11 \\
\bottomrule
\end{tabular}
\caption{
Statistics of the \cslfind{} annotations. CNSL-covered glosses have corresponding dictionary entries, whereas uncovered glosses are described from cross-video evidence and normalized using related CNSL entries and descriptive conventions.
}
\label{tab:cslfind_statistics}
\end{table}

Before formal annotation, all annotators studied a shared guideline specifying the required articulatory attributes, terminology, and descriptive granularity. 
Initial descriptions were constructed from multiple video instances and normalized using CNSL. 
After sequence-level composition and LLM-assisted linguistic refinement, the sign-language expert reviewed all final descriptions and corrected unsupported, ambiguous, or inconsistent action content. 
Any disagreement was resolved through discussion between the original annotator and the expert.

\begin{table}[t]
\centering
\setlength{\tabcolsep}{5.0pt}
\begin{tabular}{lcc}
\toprule
\textbf{Criterion}
& \textbf{Mean $\uparrow$}
& \textbf{Std. $\downarrow$} \\
\midrule
Action accuracy & 4.75 & 0.47  \\
Attribute completeness & 4.23 & 0.41 \\
Linguistic clarity & 4.27 & 0.48 \\
\midrule
Overall & 4.41 & 0.45 \\
\bottomrule
\end{tabular}
\caption{
Human evaluation of annotation quality on 100 randomly sampled descriptions by 3 independent evaluators. Each criterion is rated on a five-point Likert scale, where a higher score indicates better quality. 
}
\label{tab:annotation_quality}
\end{table}

To further evaluate annotation reliability, we randomly sample 100 sign-unit-level descriptions and invite 5 independent evaluators to assess each description in terms of action accuracy, attribute completeness, and linguistic clarity using a five-point Likert scale. 
We report the mean score and standard deviation for each criterion in Table~\ref{tab:annotation_quality}.


\subsection{LLM-Assisted Linguistic Refinement}

\begin{figure}[t]
\centering
\includegraphics[width=0.9\linewidth]{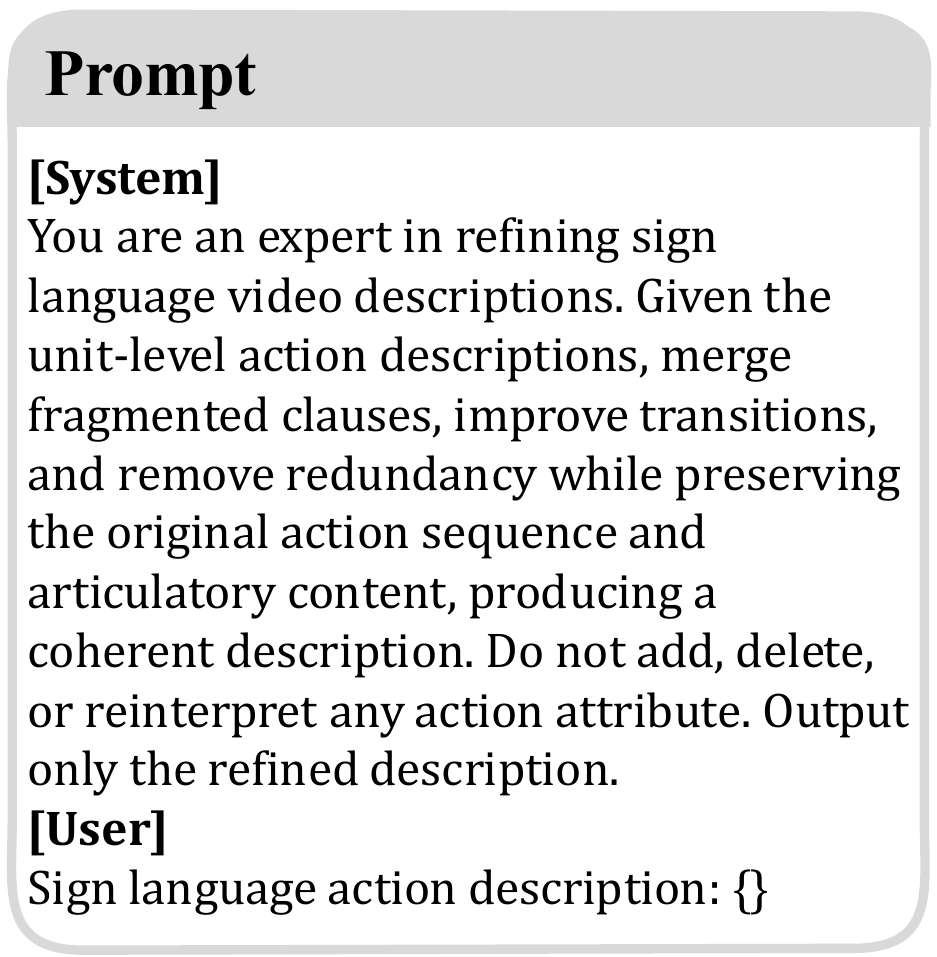}
\caption{
Illustration of the refinement prompt. Guided by the prompt, the LLM reorganizes clauses and removes redundant expressions from the initial action descriptions while preserving the original action sequence, thereby producing a coherent, fine-grained description.
}
\label{fig_prompt}
\end{figure}

GPT-5~\cite{singhOpenAIGPT5System2025} is used only to improve the fluency and syntactic coherence of the concatenated gloss-level descriptions. The input contains the ordered descriptions of all glosses in a video, and the model is explicitly instructed to preserve their action order and articulatory content. It may merge fragmented clauses, remove linguistic redundancy, and improve transitions, but must not add, delete, or reinterpret any action attribute. The complete prompt and decoding configuration are provided in Figure~\ref{fig_prompt}.

\section{Experiments}
\subsection{Dataset Details}\label{sec_app_datasets}
We conduct experiments on three publicly available continuous Sign Language Translation benchmarks. CSL-Daily is used for both description construction and supervised training with fine-grained action annotations. To further examine whether the learned action-semantic knowledge generalizes beyond the source setting, we additionally evaluate \cslfind{} on Phoenix14T and OpenASL. The detailed characteristics and statistics of each dataset are described below.

\begin{itemize}
    \item \textbf{Phoenix14T}: Phoenix14T~\cite{camgoz2020slrt} is a continuous Sign Language Translation dataset collected from German news and weather forecast programs. It contains 8,257 sign language video clips performed by 9 signers and covers approximately 2,887 German words. The official split consists of 7,096 training samples, 519 validation samples, and 642 test samples. Each video is paired with a German natural language sentence.

    \item \textbf{CSL-Daily}: CSL-Daily~\cite{zhou2021signbt} is a large-scale continuous Sign Language Translation dataset designed for daily-life scenarios. It contains 20,654 sign language videos, covers 2,343 Chinese words, and is divided into 18,401 training samples, 1,077 validation samples, and 1,176 test samples. Each video is paired with a Chinese natural language sentence. 
 
    \item \textbf{OpenASL}: OpenASL~\cite{shi2022openasl} is a large-scale open-domain Sign Language Translation dataset containing real-world ASL videos collected from online video platforms and their corresponding English subtitles. The dataset includes approximately 98,417 Video--Text pairs, covering around 288 hours of video content and involving more than 200 signers. Compared with datasets collected in controlled environments or restricted domains, OpenASL exhibits greater diversity in scenes, signers, and domains, making it suitable for evaluating gloss-free Sign Language Translation models in real-world settings.
\end{itemize}

\subsection{Implementation Details}\label{sec_app_implementation}
\paragraph{Data Preprocessing.}
All sign video frames are first resized to $256 \times 256$ pixels and then cropped to $224 \times 224$ pixels, using random cropping during training and center cropping during inference. The videos are subsequently sampled at a temporal ratio of 0.25, with random sampling used during training and uniform sampling during inference. The sampled frames are encoded into temporal feature representations by the TemporalConv module. During training, we use the VIDAUG\footnote{\url{https://github.com/okankop/vidaug}} library to apply data augmentations such as random rotation, resizing, and translation, improving the model’s robustness to variations in signing style and viewpoint.

\begin{table}[t]
\centering
\begin{tabular}{c|ccccc}
\toprule
\textbf{$\lambda$} & \textbf{R} & \textbf{B-1} & \textbf{B-2} & \textbf{B-3} & \textbf{B-4}  \\
\midrule
0.1 & 49.12 & 49.72 & 36.79 & 27.82 & 21.61 \\
0.3 & 49.77 & 50.80 & 37.87 & 28.76 & 22.40 \\
0.5 &\textbf{51.67} &\textbf{53.14} &\textbf{39.60} &\textbf{30.05} &\textbf{23.51} \\
0.8 & 51.29 & 52.62 & 39.31 & 29.66 & 23.24   \\
1.0 & 51.00 & 52.53 & 39.17 & 29.42 & 23.10 \\
\bottomrule
\end{tabular}
\caption{Study on the description-related loss weight \textbf{$\lambda$}.}
\label{tab:csl_lambda_d}
\end{table}

\begin{table}[t]
\centering
\begin{tabular}{c|ccccc}
\toprule
\textbf{$\gamma$} & \textbf{R} & \textbf{B1} & \textbf{B2} & \textbf{B3} & \textbf{B4} \\
\midrule
1.0 & 50.62 & 51.57 & 38.45 & 29.19 & 22.75 \\
2.0 &\textbf{51.67} &\textbf{53.14} &\textbf{39.60} &\textbf{30.05} &\textbf{23.51} \\
3.0 & 51.58 & 52.95 & 39.40 & 29.88 & 23.19 \\
4.0 & 51.10 & 52.44 & 38.99 & 29.49 & 22.89 \\
\bottomrule
\end{tabular}
\caption{Study on the KL regularization temperature \textbf{$\gamma$}.}
\label{tab:csl_temperature}
\end{table}

\paragraph{Model Configuration.}
The visual encoder employs an ImageNet-pretrained ResNet-18~\cite{heDeepResidualLearning2016} backbone followed by a TemporalConv module comprising a Conv1D layer with a kernel size of 3, Batch Normalization~\cite{ioffeBatchNormalizationAccelerating2015}, and ReLU activation. The Visual Encoder, Text Encoder, and Decoder are initialized from the pre-trained mBART-large-50~\cite{liuMultilingualDenoisingPretraining2020} model. Specifically, the 12-layer target text encoder remains frozen, while the encoder component of the Visual Encoder, the descriptive text encoder, and the Decoder are parameter-efficiently fine-tuned using LoRA~\cite{huLoRALowRankAdaptation2021}.

\paragraph{Hyperparameters.}
Both training stages use the Adam optimizer. In the first stage, the initial learning rate is set to $1\times10^{-2}$, training is conducted for 80 epochs, and the batch size is set to 16. In the second stage, the initial learning rate is set to $2\times10^{-2}$, with the same training duration of 80 epochs. In addition, the weight of the description-path loss is set to $0.5$ for CSL-Daily and $0.1$ for Phoenix and OpenASL, respectively. The temperature coefficient for KL regularization  $\gamma$ is set to $2.0$. As reported in Tables~\ref{tab:csl_lambda_d} and Table~\ref{tab:csl_temperature}, these settings achieve the best performance. In particular, a moderate $\lambda$ effectively exploits the fine-grained descriptions without overemphasizing the description branch, while an appropriate temperature $\gamma$ provides informative soft targets for regularization.

\begin{table}[t]
\centering
\begin{tabular}{l|cc}
\toprule
Source Alignment & R & B-4 \\
\midrule
Video--Description & \textbf{51.54} & \textbf{27.62} \\
Video--Text & 44.91 & 23.75 \\
w/o Source Supervision
& 46.13 & 25.01 \\
\bottomrule
\end{tabular}
\caption{Effect of Source-Domain Supervision on Transfer.}
\label{tab:source-supervision}
\end{table}

\begin{table}[t]
\centering
\begin{tabular}{c|ccccc}
\toprule
\textbf{Setting} & \textbf{R} & \textbf{B1} & \textbf{B2} & \textbf{B3} & \textbf{B4} \\
\midrule
w/o Desc. & 40.46 & 42.91 & 32.06 & 24.96 & 20.26 \\

w/ Desc. &\textbf{43.25} &\textbf{45.11} &\textbf{34.09} &\textbf{26.89} &\textbf{22.05} \\

\bottomrule
\end{tabular}
\caption{Visual backbone generalization on PHOENIX14T with CLIP ViT-L/14 as the visual backbone.}
\label{tab:visual_backbone}
\end{table}

\subsection{Additional Ablation Studies}
\paragraph{Effect of Source-Domain Supervision on Transfer.}
To examine whether the transfer gains arise merely from additional source-domain training, we replace Video–Description alignment on CSL-Daily with Video–Text alignment, using the corresponding translations instead of action descriptions. We use the same source videos and keep all other settings unchanged. In both settings, PHOENIX14T videos are fed into the source-trained visual encoder to extract auxiliary features for subsequent target-domain training. As reported in Tables~\ref{tab:source-supervision}, This replacement reduces PHOENIX14T BLEU-4 from 27.62 to 23.75, a decrease of 3.87 points, falling below the baseline of 25.01. These results support the value of description-guided transfer beyond additional source-domain training alone. 

\paragraph{Visual Backbone Generalization.}
To examine whether the gains from description supervision extend beyond the ResNet-18 configuration, we conduct an additional experiment with CLIP ViT-L/14~\cite{radford2021CLIP} as the visual backbone on PHOENIX14T. As shown in Table~\ref{tab:visual_backbone}, under the same backbone configuration and with the original training hyperparameters, description enhancement improves BLEU-4 from 20.26 to 22.05 (+1.79), confirming its effectiveness on the Transformer-based backbone.

\end{document}